\pdfoutput=1
\documentclass[10pt,twocolumn,letterpaper]{adobe_research}
\usepackage[pagenumbers]{cvpr}

\usepackage{pifont}
\usepackage{makecell}

\usepackage{microtype}
\usepackage[bottom]{footmisc}

\newcommand{\methodname}{EditAnimate\xspace}
\usepackage{algorithm}
\usepackage{algpseudocode}
\definecolor{icgreen}{HTML}{2E8B57}

\usepackage{colortbl}
\definecolor{icrow}{HTML}{E8F3EC}
\definecolor{cvprblue}{rgb}{0.21,0.49,0.74}
\usepackage[breaklinks,colorlinks,allcolors=cvprblue]{hyperref}
\hypersetup{pdftitle={Beyond Motion Copying: Instruction-Guided Character Animation via Instruction Contrast},
  pdfauthor={Luchao Qi, Ishan Rajendrakumar Dave, Jui-Hsien Wang, Jiaye Wu, Jun Myeong Choi, Rushikesh Zawar, Roni Sengupta, Xue Bai}}
\makeatletter
\renewcommand{\abstract}[1]{\def\abstractlist{{\color{adobefg} #1}}}
\renewcommand\affiliation[2][]{\addtolist[#1]{#2}{\affiliationlist}{\affiliationformat}{, }}
\makeatother

\title{Beyond Motion Copying: Instruction-Guided Character Animation via Instruction Contrast}
\author[1,2,*]{Luchao~Qi}
\author[2]{Ishan~Rajendrakumar~Dave}
\author[2]{Jui-Hsien~Wang}
\author[3]{Jiaye~Wu}
\author[1]{Jun~Myeong~Choi}
\author[2]{Rushikesh~Zawar}
\author[1]{Roni~Sengupta}
\author[2]{Xue~Bai}
\affiliation[1]{UNC Chapel Hill}
\affiliation[2]{Adobe}
\affiliation[3]{University of Maryland}
\contribution[*]{Work done during an internship at Adobe}
\abstract{
Character image animation aims to animate a character in a still image using the motion from a reference video, and existing methods are designed to reproduce this motion faithfully.
However, creators often need to modify specific motion attributes in real-world videos, such as the direction of movement or the pose of a limb, while preserving the rest of the motion.
We present \methodname, a method that follows the reference video while making edits specified by a text instruction.
We find that naively fine-tuning video generative models on pairs of videos with and without the requested edits leads to a failure we call the \emph{reference shortcut}: the model tends to copy the reference motion and ignore the instruction.
It occurs because the image and the reference video determine most of the target video, allowing the model to achieve a low training loss without following the instruction.
To address this problem, we propose the \emph{instruction contrast}, an additional term in the flow-matching objective that encourages the model to focus on fine-grained motion differences induced by the text instruction.
Although fine-tuned only on rendered videos, \methodname generalizes to real people and filmed motions, as well as to cartoon and animal characters. On in-the-wild videos, it makes the requested edits while preserving the remaining reference motion better than all compared methods, including commercial systems.
}

\adobedata[Project Page]{\url{https://editanimate.github.io}}

\begin{document}
\maketitle
\begin{figure*}[t]
  \centering
  \includegraphics[width=\textwidth]{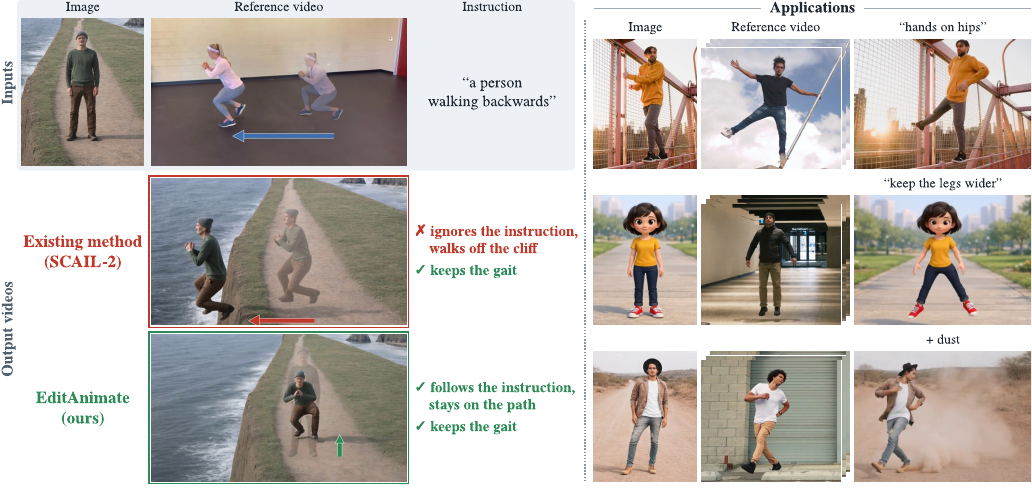}
  \caption{\textbf{\methodname edits the motion of a reference video with a text instruction.} Left: a character animation model (SCAIL-2) copies the moving direction of the reference video and walks off the cliff, whereas \methodname walks backwards, as instructed, in the crouched gait of the motion reference. Right: more applications, such as a fine-grained instruction, a cartoon character and a scene effect.}
  \label{fig:teaser}
  \vspace{-10pt}
\end{figure*}

\section{Introduction}
\label{sec:intro}
Character image animation brings a character in a still image to life with the motion of a reference video~\cite{hu2024animateanyone,xuMagicAnimateTemporallyConsistent2023}, which carries what text alone cannot describe, such as gait, rhythm and timing~\cite{gengMotionPromptingControlling2025}.
As a lightweight alternative to costly motion capture, rigging and rendering~\cite{yanSCAILStudioGradeCharacter2026,zhangFlexiActFlexibleAction2025}, creators often drive it with stock clips or earlier footage recorded for another setting: a crouched sideways walk from a studio clip may step off a cliff path in a new photo, or a dance may need the hands kept on the hips.
Animators have long edited captured motion instead of re-recording it~\cite{witkin1995motion,bruderlin1995motion,athanasiouMotionFixTextDriven3D2024}, but in video, each such adjustment requires filming a new reference~\cite{burgertMotionV2VEditingMotion2025}, whereas a short text instruction states the edit directly.
This calls for animating the character in an image with a reference video while making only the edits that the text requests (\cref{fig:teaser}).\looseness=-1

Recent video generation models accept an image, a video and text together, but they often miss the requested change or fail to keep the reference motion. 
Character animation models such as SCAIL-2~\cite{yanSCAIL2UnifyingControlled2026} copy the reference motion but cannot change it. They are designed to replicate the reference faithfully~\cite{chengWanAnimateUnifiedCharacter2025}, and their text prompts describe the scene or the camera, not the motion~\cite{wangWanAnimate2PushingApplication2026,teamKlingMotionControlTechnicalReport2026}. SCAIL-2 thus copies the sideways travel of the reference and walks off a cliff, whereas walking backwards, as instructed, would keep the person on the path (\cref{fig:teaser}, left).
General video editing models~\cite{kulikovVersatileEditingVideo2026,maiEasyV2VHighqualityInstructionbased2025}, in turn, can change the motion as a text instruction asks, but usually in video-to-video editing settings, so the result keeps the person and the background of the reference video instead of those of the given image.

\begin{figure}[t]
  \centering
  \includegraphics[width=\linewidth]{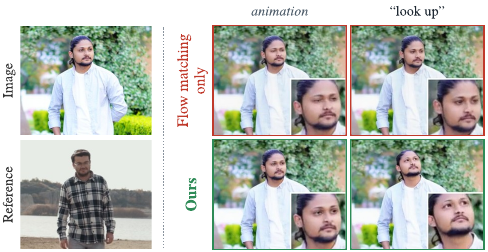}
  \caption{\textbf{Reference shortcut and its fix.} Outputs for a real photograph and a filmed reference, without an edit (\emph{animation}) and with ``look up''. Flow matching alone keeps the head level in both. With the instruction contrast, \methodname looks up as instructed.}
  \label{fig:shortcut}
  \vspace{-10pt}
\end{figure}

To solve this task, one can fine-tune a video generator on pairs of a reference video and a target video in which the person performs the same motion with or without the desired edit. Such pairs are rarely filmed in the real world, but we can render them from 3D motion datasets that contain motions before and after such edits~\cite{masonRealTimeStyleModelling2022,athanasiouMotionFixTextDriven3D2024}. However, even on these pairs, fine-tuning with the standard flow-matching loss does not solve the task. The model still copies the reference motion and often ignores the instruction, so its videos with and without an edit such as ``look up'' are nearly the same (\cref{fig:shortcut}). We call this failure the \emph{reference shortcut}. 
Consider two training targets for the same image and reference video, one with the edit ``look up'' and one without. Since they show the same person in the same scene performing the same walk and differ only in the head, a model that copies the reference motion already reproduces almost all of both targets. What the instruction changes is therefore only a small part of the training loss (\cref{sec:method:contrast}), which gives the model little reason to~read~the~\mbox{instruction}.\looseness=1 

We therefore make the instruction count in the loss with an additional term, the \emph{instruction contrast}. For the two targets above, the contrast requires the difference between the model's two predictions to match the difference between the targets, which is exactly the requested change, here the raised head. Since the person, the scene and the rest of the motion cancel in this difference, the model can lower this term only by following the instruction.
The contrast changes only the training loss and thus adds no cost at inference.
With the instruction contrast, \methodname makes the requested change and keeps the rest of the reference motion (\cref{fig:shortcut,fig:teaser}). Though trained only on rendered videos, it works on real photographs and filmed motions. On the real-world edit items, it makes the requested change in 87\% and does so while keeping the rest of the reference motion in 76\%, against at most 80\% and 61\% for the other methods, including commercial systems. Our contributions are:
\begin{itemize}
  \item We identify an under-explored gap: animating a person with a reference motion while changing what a text instruction asks for. Current animation and video models, including commercial systems, often fail to do both.
  \item We trace the failure of fine-tuning on video pairs, the reference shortcut, to the small share of the instruction in the training loss, and remove it with the instruction contrast.\looseness=-1
  \item We build evaluations both on real photographs with filmed references and on rendered videos with ground truth, on which \methodname outperforms all compared methods.
\end{itemize}

\section{Related work}
\label{sec:related}

\paragraph{Video-driven character animation.}
Character image animation makes the character in an image perform the motion of a reference video or of poses extracted from it~\cite{hu2024animateanyone,xuMagicAnimateTemporallyConsistent2023,wangUniAnimateTamingUnified2024,tanAnimateXUniversalCharacter2024,luo2025dreamactorm1,chengWanAnimateUnifiedCharacter2025,yanSCAILStudioGradeCharacter2026}. Recent methods increasingly take the reference frames directly as input~\cite{luoDreamActorM2UniversalCharacter2026,yanSCAIL2UnifyingControlled2026,wangWanAnimate2PushingApplication2026}.
All these methods aim at faithful transfer, and their training and evaluation favor it~\cite{chengWanAnimateUnifiedCharacter2025,yanSCAILStudioGradeCharacter2026,yanSCAIL2UnifyingControlled2026,luoDreamActorM2UniversalCharacter2026}. 
Since the image in training is a frame of the reference video~\cite{hu2024animateanyone}, these models tend to adopt the reference viewpoint instead of the image's. A similar failure is reported for mismatched body scale and rotation~\cite{yoon2024tpc}. Their optional text prompt describes the output or controls the camera viewpoint~\cite{wangWanAnimate2PushingApplication2026} or the scene and clothing~\cite{teamKlingMotionControlTechnicalReport2026}. Edits of the motion itself use explicit controls, such as a new path or a replacement motion generated from text~\cite{liangRealisMotionDecomposedHuman2025,liu3DSceneAdaptiveTrajectoryControllable2026}, or an example video~\cite{qianPersonaAnimatorPersonalizedMotion2025}.
However, none of these models is trained or evaluated on instructions that change selected attributes of the reference motion while keeping the rest. The concurrent IntentAnimator~\cite{intentanimator2026} starts from key poses and action texts, not a reference video, and PrevizWhiz~\cite{huPrevizWhizCombiningRough2026} drives the whole video with either a reference skeleton or free text. We instead change only what the instruction asks for.\looseness=-1

\paragraph{Text-driven 3D motion editing.}
Editing part of a captured motion while keeping the rest is a classic problem~\cite{witkin1995motion,gleicherMotionEditingSpacetime1997}.
Text-driven editors inpaint with motion diffusion~\cite{tevetHumanMotionDiffusion2022}, let a large language model write editing programs~\cite{goelIterativeMotionEditing2024}, or learn from triplets of source, target and edit instruction~\cite{athanasiouMotionFixTextDriven3D2024,liSimMotionEditTextBasedHuman2025,jiangDynamicMotionBlending2025,shiOmniSupervisedMotionEditing2026}. Motion stylization changes how an action is performed, for example making a walk proud or crouched~\cite{masonRealTimeStyleModelling2022,zhongSMooDiStylizedMotion2024}.
\mbox{Edits} like ours instead change the direction, the speed or one body part, as in 3D editing benchmarks~\cite{athanasiouMotionFixTextDriven3D2024,jiangDynamicMotionBlending2025}. Combining a body-part action with a walk is studied as spatial composition~\cite{athanasiou2023sinc}.
However, these methods edit 3D body motion, so a filmed motion must first be reconstructed in 3D~\cite{shenWorldGroundedHumanMotion2024}, as in ExpertEdit~\cite{somayazuluExpertEditLearningSkillAware2026}. We instead use the reference video directly, without 3D reconstruction. As a baseline, we build such a 3D cascade that animates the image with the edited motion.\looseness=-1

\begin{figure*}[t]
  \centering
  \includegraphics[width=\textwidth]{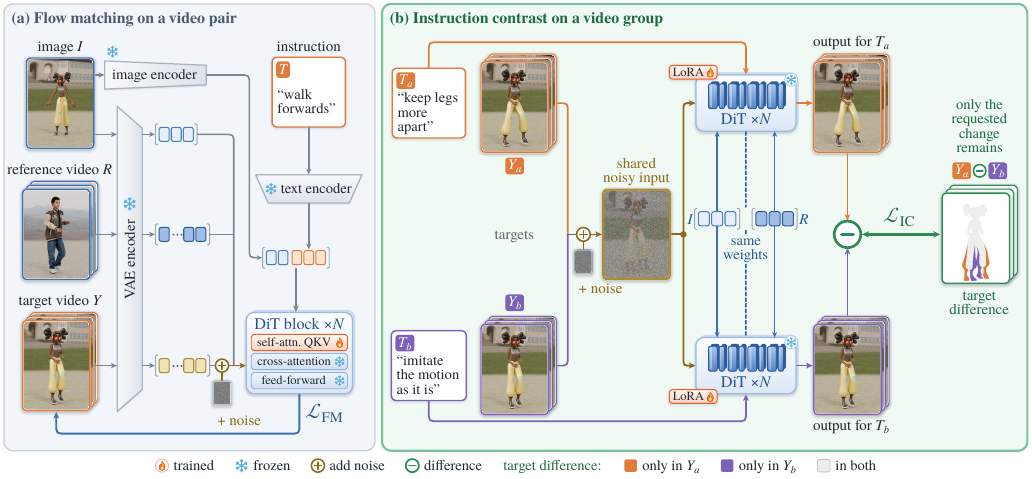}
  \caption{\textbf{Overview of \methodname.} (a)~On a video pair, the DiT denoises the target $Y$ given its first frame $I$, the reference $R$ and the instruction $T$. (b)~In a video group, where only the instruction differs, the targets for an edit $T_a$ and the copy instruction $T_b$ form one shared noisy input. The instruction contrast $\mathcal{L}_{\mathrm{IC}}$ matches the difference of the two outputs to that of the targets, where what $I$ and $R$ explain cancels.}
  \label{fig:method}
  \vspace{-10pt}
\end{figure*}

\paragraph{Motion transfer and video motion editing.}
Motion transfer and customization methods use general video generators to reproduce the motion of a reference video with new subjects and scenes. They fine-tune on the reference~\cite{zhaoMotionDirectorMotionCustomization2023}, guide sampling~\cite{yatimSpaceTimeDiffusionFeatures2023,lingMotionCloneTrainingFreeMotion2024} or feed it to a trained model~\cite{ressler-antalDisMoDisentangledMotion2025,bianVideoAsPromptUnifiedSemantic2025}. Here, the text prompt describes the output, and the reference video determines the motion~\cite{zhaoMotionDirectorMotionCustomization2023}.
Conversely, video motion editors take a source video and change how its subject moves, guided by skeletons~\cite{tuMotionEditorEditingVideo2023}, trajectories~\cite{mouReVideoRemakeVideo2024,burgertMotionV2VEditingMotion2025} or text~\cite{kulikovVersatileEditingVideo2026,maiEasyV2VHighqualityInstructionbased2025}. The edit stays in the source video or a version with a new appearance. The concurrent RVD~\cite{yuanReimagineVideoDynamics2026} edits a learned motion token with text and also starts from the source video's first frame or an edit of it. Unified video models accept an image, a video and text, but mostly edit the input video~\cite{jiangVACEAllinOneVideo2025,web-minimax-h3}. In contrast, we transfer the edited reference motion to an image that is neither a frame of the reference nor an edit of one.

\paragraph{Objectives that compare predictions.}
Classifier-free guidance~\cite{ho2022cfg}, concept sliders~\cite{gandikota2024sliders} and delta denoising score~\cite{hertz2023dds} compare a diffusion model's predictions for two prompts at one noisy input, to guide sampling, to learn an attribute control or to edit an image. Contrastive and preference objectives push the predictions for a correct and a wrong condition apart or rank them~\cite{stoica2025contrastive,li2025superedit,shiOmniSupervisedMotionEditing2026,yuksekgonul2023bags,wallace2024diffusiondpo}. Remedies for related imbalances, an over-reliance on the input image~\cite{zhao2024identifying} and the neglect of motion text~\cite{wang2025motif}, change the noise on the image or weight the moving pixels. Our instruction contrast instead trains the prediction difference for two correct instructions to equal that between their targets.

\section{Method}
\label{sec:method}

Given a reference video $R$, a text instruction $T$ and an image $I$ of a person, \methodname generates a target video $Y$ that starts from the image $I$ and changes the reference motion as the instruction $T$ asks, such as the moving direction, the pose of a limb or the speed, while keeping the other attributes of the motion.
\methodname fine-tunes a pretrained animation model (\cref{sec:method:base}) on rendered videos (\cref{sec:method:data}) in two stages (\cref{sec:method:training}). 
To make the model follow fine-grained edits, we add the instruction contrast to the loss (\cref{sec:method:contrast,fig:method}).

\subsection{Preliminaries}
\label{sec:method:base}
We build on the animation model Wan-Animate-2~\cite{wangWanAnimate2PushingApplication2026}, a diffusion transformer (DiT) based on the Wan video foundation models~\cite{wanWanOpenAdvanced2025}.
A reference stream encodes the reference video $R$, and a target stream generates the target video $Y$ through the same transformer blocks. The target stream attends jointly to its own tokens and to the keys and values of the reference stream. Its cross-attention reads the text embedding of the instruction $T$ and the tokens of the image $I$, and the encoded image also serves as the first frame of $Y$ (\cref{fig:method}).
The model is trained with flow matching~\cite{lipman2023flowmatching,liu2023rectifiedflow}.
Specifically, at noise level $\sigma \in [0,1]$, from the clean video at 0 to pure noise at 1, the noisy input is $x_t = (1-\sigma)\,Y + \sigma\,\epsilon$ with standard Gaussian noise $\epsilon$. The DiT $v_\theta$ predicts the velocity $v = \epsilon - Y = (x_t - Y)/\sigma$ with the loss
\begin{equation}
  \mathcal{L}_{\mathrm{FM}} = \lambda(\sigma)\,\bigl\lVert v_\theta(x_t, \sigma \mid I, R, T) - v \bigr\rVert^2 ,
  \label{eq:fm}
\end{equation}
where $\lambda(\sigma)$ is the base model's weight per noise level.

\subsection{Training data}
\label{sec:method:data}
Training needs examples $(I, R, T, Y)$ in which the person in $I$ performs the motion of $R$ and changes only what $T$ asks for. Such videos are rarely filmed, so we render them from 3D motion datasets, in two pools (\cref{fig:method}): about 1.6M \emph{video pairs} for motion transfer and coarse edits, and 10{,}695 \emph{video groups} with 43{,}719 pairs and 31{,}291 distinct edit instructions mainly for fine-grained edits.

\paragraph{3D motion.}
In 100STYLE~\cite{masonRealTimeStyleModelling2022}, each motion has a \textit{motion style}, that is, how it is performed, such as ``proud'' or ``crouched'', and a \textit{motion content}, such as ``walking forwards''. The dataset records 100 styles, each with several contents. Mixamo~\cite{web-mixamo} and the generator Kimodo~\cite{rempeKimodoScalingControllable2026} add more styles and contents. MotionFix~\cite{athanasiouMotionFixTextDriven3D2024} instead provides fine-grained edits: AMASS~\cite{mahmoodAMASSArchiveMotion2019} motions before and after a change named by an instruction, such as ``walk longer steps''.

\paragraph{Rendering.}
Since 3D motion has no appearance, we retarget it to scanned people and rigged Mixamo characters and render it in Blender, with the reference video $R$ and the target video $Y$ on two different characters (\cref{fig:method}a). We use 367 such characters, 50 of them stylized. The two videos have independent cameras and often different environments, high-dynamic-range (HDRI) panoramas that also light the characters, so the model must take the motion from $R$ and ignore its appearance, background, lighting and camera~\cite{fang20263dimo}. In about half the reference videos, the camera also moves. As in image-to-video animation~\cite{zhangSteadyDancerHarmonizedCoherent2026,wangUniAnimateTamingUnified2024,tanUniMoCaUnifyingMotion2026}, the image $I$ is the first frame of $Y$, and the target blends from the pose of $I$ into the motion (details in the supplementary material,~SM).

\paragraph{Video pairs.}
With 100STYLE and Mixamo motions, $T$ changes the content (a coarse edit), and $Y$ keeps the style of $R$. For example, if $R$ shows a proud walk forwards and $T$ asks to walk backwards, $Y$ shows a proud walk backwards. Directions such as ``backwards'' are relative to the body of the person in $I$, whatever the viewpoints (\cref{fig:teaser}, left). The \emph{copy instruction}, such as ``imitate the motion as it is'', asks to perform the reference unchanged.

\paragraph{Video groups.}
A video group is a set of pairs that share $I$ and $R$ and differ only in $T$, for example an edit and the copy instruction (\cref{fig:method}b). MotionFix provides such groups directly, one source motion with several of its annotated edits. Since its motions mostly have a neutral style, we also build groups on 100STYLE, Kimodo and Mixamo motions, from forward and backward walks and from edits made by procedural operators on the 3D skeleton, such as two-bone inverse kinematics for the arms and legs, which leave the rest of the motion unchanged.

\subsection{Training}
\label{sec:method:training}
We train in two stages that mirror the training of our base model~\cite{wangWanAnimate2PushingApplication2026}, which first trained the query, key and value projections of its self-attention layers for animation and then added low-rank adaptation (LoRA) adapters on its cross-attention layers for text-driven camera control.
\emph{Stage 1} likewise trains the self-attention projections on the rendered video pairs, which preserve the motion style while keeping or changing the content. The model thus learns to transfer the reference motion relative to the direction that the person in the image faces. It also learns to take the content from the instruction and to ignore the identity, background and camera of the reference.
\emph{Stage 2} adds the fine-grained edit instructions as a new text-driven capability. It trains LoRA adapters~\cite{hu2022lora} on the cross-attention layers, which the reference and target streams share, using the video groups mixed with the video pairs of stage 1.
Both stages use \cref{eq:fm}, and stage 2 adds the instruction contrast (\cref{sec:method:contrast}).

\subsection{Reference shortcut and instruction contrast}
\label{sec:method:contrast}

\begin{figure}[t]
  \centering
\includegraphics[width=\linewidth]{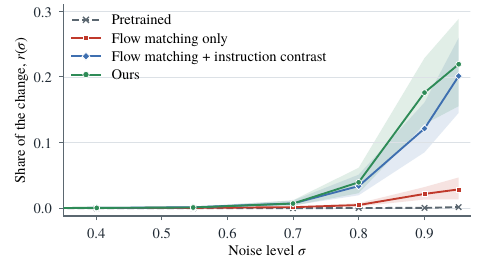}
  \caption{\textbf{Share of the requested change} $r(\sigma)$ in single-step predictions for an edit and the copy instruction. Flow matching alone keeps it near 0. The contrast raises it at the high noise levels, most in our final model (\cref{tab:ablation}).}
  \label{fig:rsigma}
  \vspace{-10pt}
\end{figure}

\paragraph{The reference shortcut.}
Trained with the flow-matching loss alone, the model transfers the reference motion but often ignores a fine-grained edit instruction. Its outputs for an edit and for the copy instruction differ little (\cref{fig:shortcut}), although only the instruction distinguishes their targets. To measure this, we take two pairs $a$ and $b$ of a group, such as an edit and the copy instruction, and denoise one noisy input $x_t$ on the path of either target with both instructions. Their predictions $f_k = v_\theta(x_t, \sigma \mid I, R, T_k)$ then differ only through the instruction. The requested change is the \mbox{difference} $\Delta v = v_a - v_b = (Y_b - Y_a)/\sigma$ of the target velocities $v_k = (x_t - Y_k)/\sigma$, and the predicted change is $\Delta f = f_a - f_b$. The share of the requested change that a single denoising step reproduces, $r(\sigma) = \langle \Delta f, \Delta v \rangle / \lVert \Delta v \rVert^2$, is 0 if the instruction is ignored. With flow matching alone, $r$ stays near 0 at every noise level (\cref{fig:rsigma}).

\paragraph{Why the instruction is ignored.}
The mean flow-matching loss of the two predictions splits exactly into a shared part, the error of the mean prediction, and an instruction part, the error of the predicted change:
\begin{equation}
  \tfrac{1}{2}\sum_{k \in \{a,b\}} \lVert f_k - v_k \rVert^2
  = \underbrace{\lVert \bar f - \bar v \rVert^2}_{\text{shared}}
  + \tfrac{1}{4}\,\underbrace{\lVert \Delta f - \Delta v \rVert^2}_{\text{instruction}} ,
  \label{eq:split}
\end{equation}
where bars denote means over $a$ and $b$. At high noise levels, the noisy inputs of the two pairs are close, so \cref{eq:split} also approximates standard training there. Only the instruction can lower the instruction part, but this part is small for three reasons. First, the image and the reference video explain most of the mean of the two targets, which share the person, the scene and most of the motion, whereas an edit such as the pose of a limb changes little of the video. Second, the instruction matters only at the noisiest levels: below $\sigma = 0.8$, $r$ is near 0 for every model (\cref{fig:rsigma}), and even at $\sigma \geq 0.8$, the instruction part is only about a quarter of the loss of a model that ignores the instruction ($\Delta f = 0$). Third, although the base model draws $\sigma \geq 0.9$ for a third of its training samples, $\lambda(\sigma)$ gives these levels only a tenth of the loss weight. We measure all three, and the resulting gradients, in the SM. Ignoring the instruction thus costs little, so fine-tuning settles on this shortcut~\cite{geirhos2020shortcut}.\looseness=-1

\paragraph{Instruction contrast.}
Standard training noises the two pairs separately, so no term compares their predictions. We instead denoise both from one shared input, $x_t = (1-\sigma)\,\tfrac{1}{2}(Y_a + Y_b) + \sigma\,\epsilon$ (\cref{fig:method}b), and train with
\begin{equation}
  \mathcal{L} = \mathcal{L}_{\mathrm{FM}} + w_\delta\,\mathcal{L}_{\mathrm{IC}},
  \qquad
  \mathcal{L}_{\mathrm{IC}} = \lVert \Delta f - \Delta v \rVert^2 ,
  \label{eq:contrast}
\end{equation}
where $\mathcal{L}_{\mathrm{FM}}$ averages \cref{eq:fm} over the two pairs at the shared input, with the targets $v_k$. By \cref{eq:split}, $\mathcal{L} = {\lambda(\sigma)\lVert \bar f - \bar v \rVert^2} + {(\lambda(\sigma)/4 + w_\delta)\lVert \Delta f - \Delta v \rVert^2}$: the \emph{instruction contrast} $\mathcal{L}_{\mathrm{IC}}$ raises only the weight of the instruction part, whereas sampling high noise levels more often~\cite{finkelson2026scena} scales both parts alike. Its target $\Delta v$ is the requested change, free of noise, and whatever does not depend on the instruction cancels in $\Delta f$. We apply the contrast only at high noise levels, where the instruction matters, and set $w_\delta$ once to match the gradient magnitude of the flow-matching terms (see SM). At $\sigma \geq 0.8$, the contrast raises $r$ six- to eightfold over flow matching alone (\cref{fig:rsigma}). A single step predicts only the average of the videos that fit its noisy input, so $r$ stays well below 1 even for a model whose samples make the edit. Still, the models rank by $r$ as by edit success in the ablation (\cref{tab:ablation}).

\begin{figure*}[t]
  \centering
  \includegraphics[width=\textwidth]{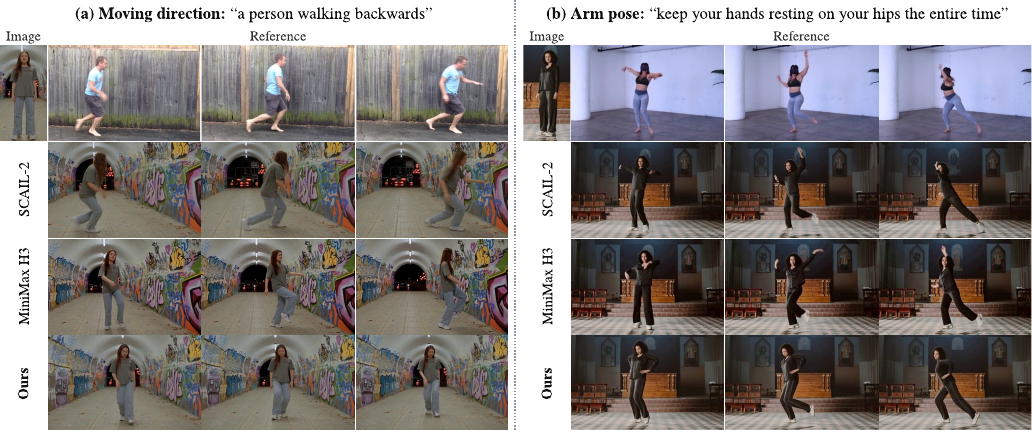}
  \caption{\textbf{Qualitative comparison} on real photographs with filmed references. Only our method makes the requested edits, a new moving direction, walking backwards away from the camera (a), and a fine-grained edit, holding the hands on the hips (b).}
  \label{fig:qualitative}
  \vspace{-10pt}
\end{figure*}

\section{Experiments}
\label{sec:experiments}

\subsection{Setup}
\label{sec:exp:setup}

\paragraph{Benchmark.}
Existing animation benchmarks have no edit instructions, so we build two test splits. The \emph{real-world split} pairs 100 real photographs with 103 filmed reference videos of dances, sports and daily activities, recorded with static, tracking and handheld cameras. Its 545 items are 435 edits of the moving direction, the speed or the pose of the arms, hands, head or legs, and 110 copies.
Since this split has no ground truth, we add a \emph{rendered split} that has it. Each of its 160 items, 130 edits and 30 copies, renders a motion on one character as the reference video, and the same or the edited motion on another character and camera as the target. The image is the first frame of the unedited target. The split's motions, from Bandai-Namco~\cite{kobayashi2023bandainamco} and AMASS~\cite{mahmoodAMASSArchiveMotion2019}, and its 14 characters are outside our training data.

\paragraph{Metrics.}
Since the real-world split has no ground truth, a vision-language model (VLM), \texttt{gpt-6-astra}, judges its outputs, as is common for conditional generation~\cite{ku2024viescore,han2025videobench}. Specifically, for each edit item, it answers whether the requested edit is made, including any named direction (\emph{edit}), and whether the rest of the reference motion, which the instruction does not ask to change, is kept (\emph{motion}). An output that does only one of the two fails the task, so we also report \emph{both}, the share with two yeses, as VIEScore takes the minimum over its criteria~\cite{ku2024viescore}.
\Cref{tab:real} reports, for each measure, the share of the 435 edit items that pass it. 
A second, open-weight VLM ranks the methods similarly (SM).
The \emph{orientation error} checks that the person keeps the facing in the image plus the turns of the performer in the reference, instead of adopting the viewpoint of the reference. Following the body-orientation protocol of MEBOW~\cite{wu2020mebow}, the facing is the direction of the torso relative to the camera, from the 3D body that GVHMR~\cite{shenWorldGroundedHumanMotion2024} recovers. We report the mean absolute angle to this expected facing, as in orientation control for image generation~\cite{min2025origen}.
On the rendered split, we \mbox{compare} each output with its target by PSNR, SSIM, LPIPS~\cite{zhangUnreasonableEffectivenessDeep2018} and FVD~\cite{unterthinerAccurateGenerativeModels2019}, as in character image animation~\cite{hu2024animateanyone,xuMagicAnimateTemporallyConsistent2023}. To measure the motion itself, we recover the 3D joints of both videos with GVHMR and report their mean per-joint position error (MPJPE), the joint error, as in 3D human motion evaluation~\cite{ionescu2014human36m}. We report it on copy items and, for edits, separately on the joints that the edit changes (edited) and on the others (unedited).

\begin{table}[t]
  \centering
  \footnotesize
  \setlength{\tabcolsep}{2.6pt}
  \caption{\textbf{Quantitative comparison on the real-world split.} Edit, Motion, Both: share of the 435 edit items with the edit made, the rest of the reference motion kept, or both. Commercial systems (gray) run through their APIs on the same items and are not ranked. Best in bold, second best underlined.}
  \label{tab:real}
  \begin{tabular*}{\linewidth}{@{\extracolsep{\fill}}l cccc@{}}
    \toprule
     & \multicolumn{3}{c}{Success rate, VLM judge (\%)$\uparrow$} & Orientation \\
    \cmidrule(lr){2-4}
    Method & Edit & Motion & Both & error ($^\circ$)$\downarrow$ \\
    \midrule
    \multicolumn{5}{@{}l}{\emph{Animation models}} \\
    Wan-Animate-2~\cite{wangWanAnimate2PushingApplication2026} & 13 & 65 & 7 & 73 \\
    SCAIL-2~\cite{yanSCAIL2UnifyingControlled2026} & 11 & 72 & 9 & 62 \\
    UniAnimate-DiT~\cite{wangUniAnimateDiTHumanImage2025} & 18 & 67 & 13 & 51 \\
    \midrule
    \multicolumn{5}{@{}l}{\emph{Reference-video and unified generators}} \\
    DisMo~\cite{ressler-antalDisMoDisentangledMotion2025} & 34 & 60 & 24 & \textbf{32} \\
    Video-As-Prompt~\cite{bianVideoAsPromptUnifiedSemantic2025} & 29 & 29 & 8 & 52 \\
    VACE~\cite{jiangVACEAllinOneVideo2025} & 16 & \textbf{84} & 14 & 84 \\
    MiniMax H3~\cite{web-minimax-h3} & \underline{71} & \underline{80} & \underline{61} & 40 \\
    \midrule
    \multicolumn{5}{@{}l}{\emph{Pipelines built for this task}} \\
    Caption relay & 62 & 51 & 35 & \underline{38} \\
    3D cascade (TMED~\cite{athanasiouMotionFixTextDriven3D2024}) & 27 & 30 & 8 & 65 \\
    \midrule
    Ours & \textbf{87} & \textbf{84} & \textbf{76} & \textbf{32} \\
    \midrule
    \multicolumn{5}{@{}l}{\textcolor{gray}{\emph{Commercial systems (not ranked)}}} \\
    \textcolor{gray}{Kling~4.0~\cite{web-kling40}} & \textcolor{gray}{46} & \textcolor{gray}{86} & \textcolor{gray}{37} & \textcolor{gray}{38} \\
    \textcolor{gray}{Gemini Omni Flash~1.2~\cite{web-gemini-omni}} & \textcolor{gray}{80} & \textcolor{gray}{72} & \textcolor{gray}{61} & \textcolor{gray}{41} \\
    \textcolor{gray}{Runway Aleph~2~\cite{web-runway-aleph2}} & \textcolor{gray}{55} & \textcolor{gray}{60} & \textcolor{gray}{37} & \textcolor{gray}{47} \\
    \bottomrule
  \end{tabular*}
  \vspace{-10pt}
\end{table}

\paragraph{Baselines.}
\label{sec:exp:baselines}
We compare with seven open models that, like \methodname, animate an image with a reference video. The character animation models Wan-Animate-2~\cite{wangWanAnimate2PushingApplication2026} (our base model), SCAIL-2~\cite{yanSCAIL2UnifyingControlled2026} and UniAnimate-DiT~\cite{wangUniAnimateDiTHumanImage2025} transfer the motion of a reference video to the person in an image. Among the reference-video and unified generators, DisMo~\cite{ressler-antalDisMoDisentangledMotion2025} and Video-As-Prompt~\cite{bianVideoAsPromptUnifiedSemantic2025} transfer it to new subjects under a text prompt. VACE~\cite{jiangVACEAllinOneVideo2025} and MiniMax H3~\cite{web-minimax-h3} accept an image, a video and text together.
In addition, we build two pipelines from existing tools. The \emph{caption relay} tests whether the reference motion can be passed on as text. A VLM describes the reference motion and rewrites the description as the instruction asks, and the image-to-video model Wan2.2-I2V~\cite{wanWanOpenAdvanced2025} animates the image from it. The \emph{3D cascade} tests whether editing the motion in 3D, where text-driven motion editors exist, suffices. It recovers the 3D motion of the reference with GVHMR~\cite{shenWorldGroundedHumanMotion2024}, edits it with the text-driven motion editor TMED~\cite{athanasiouMotionFixTextDriven3D2024}, as ExpertEdit~\cite{somayazuluExpertEditLearningSkillAware2026} does, and renders it as the reference video of our base model.
Finally, we compare with the commercial systems Kling~4.0~\cite{web-kling40}, Gemini Omni Flash~1.2~\cite{web-gemini-omni} and Runway Aleph~2~\cite{web-runway-aleph2}, which accept the same inputs. We crop and resize all outputs to $832\times480$.

\begin{table}[t]
  \centering
  \footnotesize
  \setlength{\tabcolsep}{2.0pt}
  \caption{\textbf{Quantitative comparison on the rendered split.} Joint errors on copy items (Copy) and on the joints that an edit changes (Edited) or not (Unedited). Best in bold, second best underlined.}
  \label{tab:gt}
  \resizebox{\linewidth}{!}{%
  \begin{tabular}{@{}l cccc ccc@{}}
    \toprule
     & \multicolumn{4}{c}{Video vs.\ ground truth} & \multicolumn{3}{c}{Joint error (mm)$\downarrow$} \\
    \cmidrule(lr){2-5}\cmidrule(l){6-8}
    Method & PSNR$\uparrow$ & SSIM$\uparrow$ & LPIPS$\downarrow$ & FVD$\downarrow$ & Copy & Edited & Unedited \\
    \midrule
    \multicolumn{8}{@{}l}{\emph{Animation models}} \\
    Wan-Animate-2~\cite{wangWanAnimate2PushingApplication2026} & 23.75 & 0.957 & 0.137 & 135 & 157 & 298 & 148 \\
    SCAIL-2~\cite{yanSCAIL2UnifyingControlled2026} & 22.49 & 0.949 & 0.158 & 152 & 157 & 284 & 141 \\
    UniAnimate-DiT~\cite{wangUniAnimateDiTHumanImage2025} & 23.58 & 0.952 & 0.117 & 135 & 170 & 294 & 152 \\
    \midrule
    \multicolumn{8}{@{}l}{\emph{Reference-video and unified generators}} \\
    DisMo~\cite{ressler-antalDisMoDisentangledMotion2025} & \underline{24.80} & \underline{0.958} & 0.123 & 137 & 124 & 242 & 110 \\
    Video-As-Prompt~\cite{bianVideoAsPromptUnifiedSemantic2025} & 23.32 & 0.957 & 0.124 & 432 & 173 & 276 & 156 \\
    VACE~\cite{jiangVACEAllinOneVideo2025} & 11.90 & 0.727 & 0.522 & 1206 & 193 & 338 & 186 \\
    MiniMax H3~\cite{web-minimax-h3} & 24.25 & 0.953 & 0.121 & \underline{84} & \underline{115} & \underline{177} & \underline{104} \\
    \midrule
    \multicolumn{8}{@{}l}{\emph{Pipelines built for this task}} \\
    Caption relay & 23.85 & 0.955 & \underline{0.113} & 156 & 146 & 208 & 134 \\
    3D cascade (TMED~\cite{athanasiouMotionFixTextDriven3D2024}) & 22.69 & 0.951 & 0.161 & 150 & 157 & 283 & 184 \\
    \midrule
    Ours & \textbf{25.90} & \textbf{0.964} & \textbf{0.072} & \textbf{51} & \textbf{81} & \textbf{103} & \textbf{81} \\
    \bottomrule
  \end{tabular}}
  \vspace{-10pt}
\end{table}

\paragraph{Implementation details.}
\label{sec:method:schedule}
We initialize from Wan-Animate-2 and train on 480p clips (832×480) with AdamW on 32 H200 GPUs.
Stage 1 trains on video pairs for 2{,}700 steps at a learning rate of $10^{-5}$.
Stage 2 trains LoRA adapters~\cite{hu2022lora} of rank 32 at a learning rate of $10^{-4}$ for 1{,}000 steps, with the instruction contrast on video groups. Both stages use a batch size of 64, and training takes about 3{,}400 GPU-hours. More details can be found in SM.

\subsection{Comparisons}
\label{sec:exp:main}
\paragraph{Quantitative results.}
On the real-world split (\cref{tab:real}), \methodname makes the requested edit in 87\% of the edit items, more often than every other method. The commercial Gemini Omni Flash~1.2 reaches 80\%, and the best open model, MiniMax H3, 71\%. In contrast, the character animation models rarely make the edit (at most 18\%) and keep the rest of the reference motion less often (at most 72 vs.\ 84\%). Moreover, \methodname makes the edit while keeping the rest of the reference motion more often than every other method (76 vs.\ at most 61\%).
On the rendered split (\cref{tab:gt}), it leads on every metric, and its error on the edited joints is 103 vs.\ 177\,mm for MiniMax H3.

Both pipelines that we built, the caption relay and the 3D cascade, lose much of the reference motion. The caption relay makes fewer edits than \methodname (62 vs.\ 87\%) and keeps the rest of the reference motion less often (51 vs.\ 84\%, \cref{tab:real}). On the rendered split, its error on the unedited joints is 134 vs.\ 81\,mm (\cref{tab:gt}). Thus, a description in words loses details of the reference motion, such as how pronounced the strut of a strut walk is. The 3D cascade makes the edit in only 27\% and keeps the rest of the reference motion in only 30\% (\cref{tab:real}), because the errors of recovering the motion in 3D and of rendering it again accumulate.

\paragraph{Qualitative results.}
In both examples of \cref{fig:qualitative}, the baselines copy the reference motion, and only \methodname makes the requested edit. In (a), the reference walks across the frame in profile, and the instruction asks the woman to walk backwards. SCAIL-2 and MiniMax H3 turn her sideways and copy this travel, which takes SCAIL-2 into the tunnel wall. \methodname keeps her facing the camera, and she walks backwards along the tunnel, as instructed. In (b), \methodname keeps both hands on the hips, as instructed, through the knee lifts and lunges of the dance in the reference, while SCAIL-2 and MiniMax H3 copy the arm movements of the dancer and ignore the instruction. More qualitative results are shown in the supplementary material.

\begin{figure}[t]
  \centering
  \includegraphics[width=\linewidth]{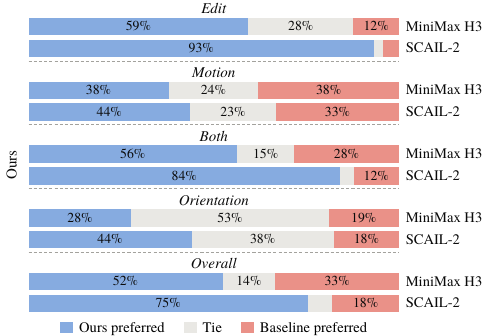}
  \caption{\textbf{User study.} Shares of pairwise votes. Raters prefer \methodname to both baselines on every criterion, except that it is level with MiniMax H3 on \emph{Motion}.}
  \label{fig:userstudy}
  \vspace{-10pt}
\end{figure}

\begin{table}[b]
  \centering
  \footnotesize
  \setlength{\tabcolsep}{1.9pt}
  \caption{\textbf{Ablation.} In stage 2, flow matching alone improves the edits slightly, while the instruction contrast improves them substantially. Ours adds video pairs to stage 2.}
  \label{tab:ablation}
  \resizebox{\linewidth}{!}{%
  \begin{tabular}{@{}l ccc cc@{}}
    \toprule
     & \multicolumn{3}{c}{Rendered split} & \multicolumn{2}{c}{Real-world split} \\
    \cmidrule(lr){2-4}\cmidrule(l){5-6}
    Method & Copy$\downarrow$ & Edited$\downarrow$ & Unedited$\downarrow$ & Edit$\uparrow$ & Orient.$\downarrow$ \\
     & (mm) & (mm) & (mm) & (\%) & ($^\circ$) \\
    \midrule
    Pretrained Wan-Animate-2 & 157 & 298 & 148 & 13 & 73 \\
    + stage 1 (video pairs) & 112 & 231 & 103 & 39 & 35 \\
    + stage 2 (video groups) & 85 & 206 & 96 & 50 & \underline{33} \\
    + instruction contrast & \underline{84} & \underline{130} & \underline{95} & \underline{83} & \underline{33} \\
    \midrule
    Ours & \textbf{81} & \textbf{103} & \textbf{81} & \textbf{87} & \textbf{32} \\
    \bottomrule
  \end{tabular}}
  \vspace{-10pt}
\end{table}

\paragraph{User study.} To complement the VLM judge of \cref{tab:real}, we also run a user study.
One hundred raters on Prolific\footnote{\url{https://www.prolific.com/}} compared \methodname with MiniMax H3 and SCAIL-2 on 70 test cases, shown side by side with the image and the reference video, without method names and in random order. 
We chose MiniMax H3, the strongest compared method in \cref{tab:real}, and SCAIL-2, the animation model that keeps the most of the reference motion.
Raters chose which output follows the instruction (\emph{Edit}), keeps the rest of the reference motion (\emph{Motion}), does both (\emph{Both}), keeps the facing (\emph{Orientation}) and is better overall (\cref{fig:userstudy}).
Like the VLM judge, they preferred \methodname for following the instruction, in 59\% of the comparisons with MiniMax H3 and in 93\% of those with SCAIL-2, and overall in 52\% and 75\%.
On keeping the rest of the reference motion, \methodname and MiniMax H3 are level (both 38\%).

\subsection{Ablation study and analysis}
\label{sec:exp:ablations}
To show the effect of the instruction contrast, we add the two training stages and the contrast in turn to the pretrained Wan-Animate-2 (\cref{tab:ablation}).
Stage 1, trained on video pairs, mainly lowers the joint error on copy items and the orientation error.\looseness=-1

To isolate the instruction contrast, we train stage 2 on the video groups without and with it. With flow matching alone, the edit success rate reaches only 50\%. Thus, the model still often ignores the instruction, the reference shortcut of \cref{sec:method:contrast} (\cref{fig:shortcut,fig:rsigma}). With the contrast, the same stage 2 raises it to 83\% and lowers the error on the edited joints from 206 to 130\,mm.
Finally, adding the video pairs to stage 2 gives our final model, with an edit success rate of 87\%.

\subsection{Applications}
\label{sec:exp:generalization}

\begin{figure}[ht]
  \centering
  \includegraphics[width=\linewidth]{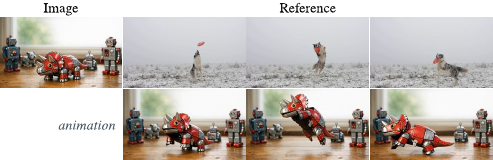}
  \caption{\textbf{Animal motion.} A tin-toy triceratops leaps like the filmed dog catching flying discs, without an edit.}
  \label{fig:general}
  \vspace{-10pt}
\end{figure}

\paragraph{Cartoon and animal characters.}
Although \methodname is fine-tuned only on rendered videos, it transfers filmed motions to cartoon and animal characters. For example, the cartoon character in \cref{fig:teaser} keeps its legs wider, as instructed, and a filmed dog's leap drives a tin-toy triceratops in \cref{fig:general} (more examples in SM). We attribute this to the variety of our rendered characters, which range from scanned people to stylized  characters.

\begin{figure}[ht]
  \centering
  \includegraphics[width=\linewidth]{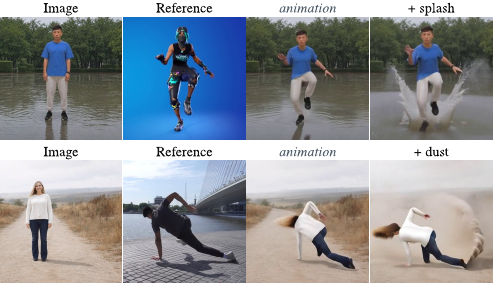}
  \caption{\textbf{Splashes and dust.} An effect sentence in the instruction adds environmental effects where the feet land.
  }
  \label{fig:effects}
  \vspace{-10pt}
\end{figure}

\paragraph{Scene effects.}
Scene effects such as splashes and dust need to be described in words, so we add an \emph{effect sentence} to the instruction. To add the effect without changing the motion, we guide the reference video and the instruction with separate scales $w_R$ and $w_T$, following InstructPix2Pix~\cite{brooks2023instructpix2pix}:
\begin{equation}
  \begin{split}
  & \hat{v} = v_\theta(x_t, \sigma \mid I, \varnothing, \varnothing) \\
  & \; + w_R \big(v_\theta(x_t, \sigma \mid I, R, \varnothing) - v_\theta(x_t, \sigma \mid I, \varnothing, \varnothing)\big) \\
  & \; + w_T \big(v_\theta(x_t, \sigma \mid I, R, T) - v_\theta(x_t, \sigma \mid I, R, \varnothing)\big),
  \end{split}
  \label{eq:guidance}
\end{equation}
where $\varnothing$ denotes the null input. A larger $w_R$ keeps the reference motion while the effect sentence adds splashes or dust where the feet land (\cref{fig:teaser,fig:effects}). For scene effects, we use $w_R = 3$ and $w_T = 5$. 

\begin{figure}[ht]
  \centering
  \includegraphics[width=\linewidth]{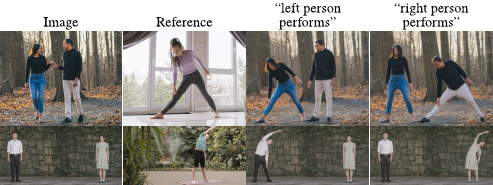}
  \caption{\textbf{Several people.} When the image shows two people, the instruction can name the person who performs the motion and ask the other to stand still.}
  \label{fig:people}
\end{figure}

\paragraph{Several people.}
In \cref{fig:general}, \methodname already animates one of several toys. Here, we further demonstrate multi-person cases. When the image shows two people, the instruction can name who performs the reference motion, such as the person on the left (\cref{fig:people}).

\section{Discussion and conclusion}
\label{sec:conclusion}

\paragraph{Limitations.}
The instruction can physically conflict with the reference motion, e.g., when a breakdancer supports the body with the hands on the ground and the instruction asks to raise the hands to the chin. \methodname then follows the instruction and produces physically implausible motion, i.e., breakdancing in the air without hand support. Future work may fine-tune a stronger video foundation model to fix this. The SM shows more failure cases.

\paragraph{Conclusion.}
We presented \methodname, which animates a character image with a reference video and changes only what a text instruction asks for. Fine-tuning on video pairs with and without an edit leads to a reference shortcut, because the instruction accounts for only a small part of the flow-matching loss, and an instruction contrast between two examples that differ only in the instruction removes it. Trained only on rendered videos, it makes the requested edits on real photographs and filmed references better than all compared methods, including commercial systems.

\paragraph{Ethics.}
Like other animation methods, \methodname could be misused to create fake videos of real people. Generated videos should therefore be clearly marked as synthetic, and a person should only be animated with their consent.

\clearpage
\ifdefined\linenumbers
  \edef\suppLineOffset{\number\value{linenumber}}
  \renewcommand{\thelinenumber}{\fillzeros[3]{\the\numexpr\value{linenumber}-\suppLineOffset\relax}}
\fi
\maketitlesupplementary

\setcounter{section}{0}\renewcommand{\thesection}{\Alph{section}}\renewcommand{\theHsection}{supp.\Alph{section}}
\setcounter{figure}{0}\renewcommand{\thefigure}{S\arabic{figure}}\renewcommand{\theHfigure}{supp.\arabic{figure}}
\captionsetup[figure]{justification=justified,singlelinecheck=false}
\setcounter{table}{0}\renewcommand{\thetable}{S\arabic{table}}\renewcommand{\theHtable}{supp.\arabic{table}}
\setcounter{equation}{0}\renewcommand{\theequation}{S\arabic{equation}}\renewcommand{\theHequation}{supp.\arabic{equation}}
\setcounter{dbltopnumber}{2}\renewcommand{\dbltopfraction}{0.95}\renewcommand{\dblfloatpagefraction}{0.75}
\setcounter{topnumber}{3}\renewcommand{\topfraction}{0.9}\renewcommand{\textfraction}{0.08}\renewcommand{\floatpagefraction}{0.75}

\newcommand{\suppsection}[1]{%
  \section{#1}%
  \addcontentsline{sct}{section}{\protect\numberline{\thesection.}#1}}
\newcommand{\supptocsubsection}[1]{%
  \subsection{#1}%
  \addcontentsline{sct}{subsection}{\protect\numberline{\thesubsection.}#1}}

\subsection*{Contents}
\begingroup
  \small
  \hypersetup{linktoc=all}
  \makeatletter
  \renewcommand*{\l@section}{\@dottedtocline{1}{0pt}{1.5em}}
  \renewcommand*{\l@subsection}{\@dottedtocline{2}{1.0em}{2.3em}}
  \@starttoc{sct}
  \makeatother
\endgroup

\suppsection{Training and inference}
\label{sec:supp:method}

\supptocsubsection{Training settings}
\label{sec:supp:training}

Stage~1 updates 3.1B parameters in the query, key and value projections of self-attention. In stage~2, we freeze these weights and train rank-32 LoRA adapters~\cite{hu2022lora} on the query, key, value and output projections of cross-attention in every block (52M parameters, 0.32\% of the transformer).
Both stages use AdamW~\cite{loshchilov2019adamw} with a batch size of 64, BF16 compute and gradient clipping at 1.0. We keep the learning rate given in \cref{sec:exp:setup} constant within each stage. Training takes about 3{,}400 GPU-hours on 32 H200 GPUs.

\supptocsubsection{Rendered training data}
\label{sec:supp:data}

We vary the camera views, characters, scenes and instructions for each training motion.

\begin{figure}[!htb]
  \centering
  \includegraphics[page=1,width=\columnwidth]{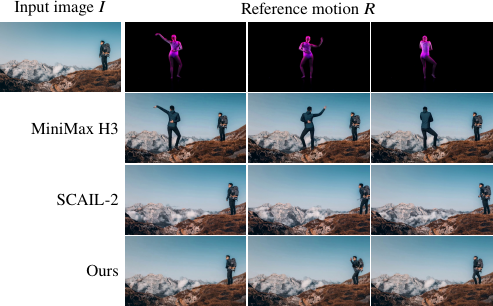}
  \caption{\textbf{Camera misalignment.} The reference dancer is centered in $R$, and the hiker stands on the right in $I$. 
  MiniMax H3 animates a second figure in the center of the ridge. SCAIL-2 keeps the hiker on the right but struggles to transfer the motion. \methodname transfers the motion to the hiker at the position shown in $I$.
  Zoom in to compare the motion.
  }
  \label{fig:supp_camera_views}
\end{figure}

The reference performer and the person in the input photograph can be seen from different viewpoints. An animation model that assumes the views coincide may place the motion at the wrong position in the scene (\cref{fig:supp_camera_views}). We therefore sample the two cameras independently so that $I$ specifies the target viewpoint. For the camera shared by $I$ and the target video $Y$, we draw the azimuth over the full circle, the elevation from $4^\circ$ to $20^\circ$ and the focal length from 35 to 70\,mm. In about half the reference videos, the camera pans, tilts, zooms or shakes. To vary appearance as well as viewpoint, we render the two motions on different characters, usually in different environments. Our 367 training characters include 50 stylized ones, and we reserve 14 additional characters for evaluation. In the 248 HDRI environments, the panorama lights the character and one of 28 floor materials matches the surrounding ground.

The photograph also fixes the starting pose, which may differ from the performer's first pose in $R$. We blend into the target motion over the first 24 frames, matching velocities at the join and using two-bone inverse kinematics on each leg to keep the supporting foot planted. To teach the model to recognize different wordings of the same request, we pair each target with alternative instructions. For copies these include ``perform the motion shown in the reference'' and ``imitate the motion as it is''. For MotionFix edits, we pair the original crowd-sourced instructions with LLM paraphrases.

\supptocsubsection{Instruction contrast and sensitivity}
\label{sec:supp:contrast}

\begin{table}[t]
  \centering
  \footnotesize
  \setlength{\tabcolsep}{2.25pt}
  \caption{\textbf{Sensitivity of the instruction contrast.}}
  \label{tab:supp_sensitivity}
  \resizebox{\ifdim\width>\linewidth\linewidth\else\width\fi}{!}{%
  \begin{tabular}{@{}l ccc cc cc@{}}
    \toprule
     & \multicolumn{3}{c}{Rendered split} & \multicolumn{2}{c}{Real-world split} & \multicolumn{2}{c}{$r(\sigma)\uparrow$} \\
    \cmidrule(lr){2-4}\cmidrule(lr){5-6}\cmidrule(l){7-8}
    Setting & Copy$\downarrow$ & Edited$\downarrow$ & Unedited$\downarrow$ & Edit$\uparrow$ & Orient.$\downarrow$ & 0.9 & 0.95 \\
     & (mm) & (mm) & (mm) & (\%) & ($^\circ$) & & \\
    \midrule
    \multicolumn{8}{@{}l}{\emph{Weight $w_\delta$} (band $\sigma \geq 0.83$)} \\
    No contrast & 85 & 206 & 96 & 50 & 33 & 0.02 & 0.03 \\
    0.07 & 84 & 141 & 95 & 79 & 33 & 0.08 & 0.14 \\
    0.13 (default) & 84 & 130 & 95 & 83 & 33 & 0.12 & 0.20 \\
    0.26 & 86 & 127 & 97 & 84 & 34 & 0.17 & 0.27 \\
    \midrule
    \multicolumn{8}{@{}l}{\emph{Noise cutoff $\sigma_{\min}$} ($w_\delta = 0.13$)} \\
    0.94 & 84 & 147 & 95 & 76 & 33 & 0.06 & 0.18 \\
    0.83 (default) & 84 & 130 & 95 & 83 & 33 & 0.12 & 0.20 \\
    0.63 & 85 & 133 & 96 & 82 & 33 & 0.11 & 0.19 \\
    \midrule
    \multicolumn{8}{@{}l}{\emph{Weight $w_\delta$ on the final data mix}} \\
    0 (no contrast) & 82 & 190 & 86 & 54 & 33 & 0.02 & 0.03 \\
    0.13 (final) & 81 & 103 & 81 & 87 & 32 & 0.18 & 0.22 \\
    \bottomrule
  \end{tabular}}
\end{table}

\paragraph{Noise band and weight.}
\looseness=-1 At high noise ($\sigma\approx1$), little of the target motion is visible in the input. The reference supplies the motion and the text specifies the edit. As $\sigma$ falls, the input increasingly constrains the motion. Even at $\sigma=0.9$, switching from copy to edit on the same input recovers only 2.2\% of the requested change in one step with flow matching alone (\cref{fig:rsigma,sec:supp:analysis}). We therefore sample contrast timesteps uniformly from the noisier half of the 1{,}000 steps. The base schedule $\sigma=5s/(1+4s)$~\cite{wanWanOpenAdvanced2025} maps unshifted time $s\geq 1/2$ to $\sigma\geq 5/6$.
Low-noise draws would dominate the contrast if included, since the target velocity difference $(Y_b-Y_a)/\sigma$ grows as $\sigma$ falls. The median ratio $\lVert\nabla\mathcal{L}_{\mathrm{FM}}\rVert/\lVert\nabla\mathcal{L}_{\mathrm{IC}}\rVert$ over four batches before stage~2 sets $w_\delta=0.13$ (\cref{eq:contrast}).

\paragraph{Loss at a shared input.}
Let $\bar f=(f_a+f_b)/2$, $\bar v=(v_a+v_b)/2$, $\Delta f=f_a-f_b$ and $\Delta v=v_a-v_b$. The two residuals are $(\bar f-\bar v)\pm(\Delta f-\Delta v)/2$. Summing their squared norms cancels the cross terms and gives \cref{eq:split}. Adding the contrast~gives
\begin{equation}
  \begin{split}
  & \tfrac{\lambda(\sigma)}{2}\textstyle\sum_k \lVert f_k - v_k \rVert^2 + w_\delta \lVert \Delta f - \Delta v \rVert^2 \\
  & \quad = \lambda(\sigma)\,\lVert \bar f - \bar v \rVert^2 + \bigl(\tfrac{\lambda(\sigma)}{4} + w_\delta\bigr)\lVert \Delta f - \Delta v \rVert^2,
  \end{split}
  \label{eq:supp_contrast_split}
\end{equation}
so $w_\delta$ increases the coefficient of the instruction term alone. The base weight $\lambda(\sigma) \propto \exp\bigl(-2(\sigma-\tfrac{1}{2})^2\bigr)-e^{-1/2}$ peaks at $\sigma=0.5$ and vanishes at 0 and 1. At a shared input, a model that ignores $T$ has $\Delta f=0$. Before timestep weighting, the instruction term in \cref{eq:split} is then $\lVert Y_a-Y_b\rVert^2/(4\sigma^2)$.

For ordinary flow matching, consider the same Gaussian draw $\epsilon$ for both targets. Each ordinary flow-matching loss retains its marginal distribution, so their expected sum is unchanged. The resulting noisy inputs differ by $(1-\sigma)(Y_a-Y_b)$.
For the contrast, both predictions use their midpoint $x_t=(1-\sigma)\bar Y+\sigma\epsilon$, where $\bar Y=(Y_a+Y_b)/2$. Holding $x_t$ fixed isolates the effect of changing the instruction. The mean target $\bar v=(x_t-\bar Y)/\sigma$ is the flow-matching target for $\bar Y$. The midpoint lies $(1-\sigma)\lVert Y_a-Y_b\rVert/2$ from either noisy input, at most $\lVert Y_a-Y_b\rVert/12$ over the default band ($\sigma\geq 5/6$). \Cref{sec:supp:rsigma} measures the response on both kinds of input.\looseness=-1

\paragraph{Sensitivity.}
The last two rows of \cref{tab:supp_sensitivity} isolate the contrast on the final training mix. With the same examples, shared inputs and 1{,}000 updates, adding the contrast raises edit success from 54\% to 87\% and lowers the error on edited joints from 190 to 103\,mm.
The first two blocks vary the weight and the noise cutoff separately on video groups. With the contrast, using only the noisiest quarter of timesteps gives the lowest edit success (76\% vs.\ 83\% for the default band). This band excludes $\sigma=0.9$, where the trained model already responds to the instruction (\cref{fig:rsigma}).

\supptocsubsection{Inference}
\label{sec:supp:inference}
The real-world photographs and filmed motion references come from Pexels. For cartoon examples, we generate the input image $I$ with gpt-image-1.5.
We use 40 Euler steps with the base flow-matching scheduler. By default, we use $w_R=1$ and $w_T=3$ in \cref{eq:guidance}. For scene effects, we increase these weights to $w_R=3$ and $w_T=5$. We apply the instruction contrast only during training.
\methodname generates up to 101 frames at 24\,fps on the real-world split. 

\begin{table}[!htb]
  \centering
  \footnotesize
  \setlength{\tabcolsep}{3pt}
  \caption{\textbf{Inference runtime and resolution.} Native frame count, resolution and median time per clip on one H200 GPU. Parameter counts cover the diffusion network.}

  \label{tab:supp_runtime}
  \resizebox{\ifdim\width>\linewidth\linewidth\else\width\fi}{!}{%
  \begin{tabular}{@{}l c c c c@{}}
    \toprule
    Method & \# params & Frames & Resolution & Runtime \\
     & & & ($W \times H$) & (min) \\
    \midrule
    SCAIL-2 & 16.4B & 101 & $896 \times 512$ & 20.0 \\

    MiniMax H3 & 33.1B & 107 & $1344 \times 768$ & 33.9 \\
    DisMo & 6.0B & 34 & $720 \times 480$ & 1.8 \\

    Video-As-Prompt & 20.7B & 101 & $848 \times 464$ & 16.5 \\
    Ours & 16.4B & 101 & $832 \times 480$ & 15.4 \\
    \bottomrule
  \end{tabular}}
\end{table}

\suppsection{Understanding the instruction contrast}
\label{sec:supp:analysis}

\paragraph{Response away from the training midpoint.}
\label{sec:supp:rsigma}
We train the contrast at the midpoint between two noisy targets. To see whether its effect carries over, we apply both instructions to a noisy sample from just one target. We use 30 rendered groups, each pairing an edit and a copy on the same $I$ and $R$ (16 arm edits, 10 head edits and 4 changes of walking direction). For each target $Y$, we form $x_t=(1-\sigma)Y+\sigma\epsilon$ at eight noise levels from $\sigma=0.1$ to $0.95$ and run one forward pass per instruction.
The projection $r(\sigma)=\langle\Delta f,\Delta v\rangle/\lVert\Delta v\rVert^2$, with $v_k=(x_t-Y_k)/\sigma$, measures the fraction of the requested change recovered in one prediction. We average over the two choices of $Y$. \Cref{fig:rsigma} plots the mean across groups with a 95\% confidence interval at the six levels from $\sigma=0.4$ onwards.
At $\sigma=0.9$, $r$ is $0.022$ for flow matching alone, $0.12$ with the contrast on video groups, and $0.18$ for the final model (\cref{fig:rsigma}). At $\sigma=0.95$, flow matching alone gives $0.029$. At the tested levels $\sigma\geq0.8$, the final model responds about eight times as strongly as the flow-matching baseline. The largest gains are on arm edits. For head edits, which affect a small region of the video, $r$ stays at or below $0.11$ for every model.\looseness=-1

\paragraph{Response at the midpoint.}
We repeat the measurement at the midpoint used in training. At $\sigma=0.9$, $r$ rises to $0.26$ for the video-group model with the contrast and $0.35$ for the final model. The difference between the two kinds of input is clearest at $\sigma=0.7$. The midpoint already gives responses of $0.17$ and $0.29$, respectively, while all models stay below $0.01$ on noisy single targets through this level. The response learned at the midpoint thus carries over to single targets most clearly at high noise.\looseness=-1

\paragraph{How much of the update comes from the instruction?}
\label{sec:supp:gradients}
With flow matching alone, the instruction term accounts for 29\% of the loss at $\sigma=0.8$ and 23\% at $0.95$. The base schedule draws 36\% of training examples at $\sigma\geq0.9$, yet this region receives only 10\% of the total loss weight. To measure how strongly the instruction influences the update, we differentiate both terms in \cref{eq:split} with respect to the stage-2 parameters.
On the same 30 groups, we compute the shared and instruction gradients $g_S$ and $g_D$, weighted by $\lambda(\sigma)$, at six noise levels from $\sigma=0.2$ to $0.95$. With flow matching alone, $\lVert g_D\rVert/\lVert g_S\rVert$ ranges from $0.18$ to $0.32$, and the gradients are nearly orthogonal. Averaged over training noise levels, the instruction contributes 5.5\% of the squared gradient norm, measured as $\langle g_D,g_S+g_D\rangle/\lVert g_S+g_D\rVert^2$. Across groups, the shared gradients partly align while the instruction gradients point in different directions, so averaging over a batch further reduces the instruction's share.
With the same averaging, the contrast raises this share to 18\%. At $\sigma=0.9$ and $0.95$, $\nabla(w_\delta\,\mathcal{L}_{\mathrm{IC}})$ partly aligns with $g_D$ and has norm $0.3$--$0.7$ times $\lVert g_S\rVert$.

\begin{figure}[!b]
  \centering
  \begingroup
  \setlength{\fboxsep}{5pt}
  \setlength{\fboxrule}{0.35pt}
  \fcolorbox{black!35}{black!2}{\begin{minipage}{\dimexpr\linewidth-2\fboxsep-2\fboxrule\relax}
    \raggedright\fontsize{8.6}{10.3}\selectfont
    \textbf{System prompt}\par\smallskip
    You are a careful, strict and blind judge of AI-generated videos. Each request shows three inputs: the image $I$, which is the intended first frame of the output, the reference video $R$, which shows only the motion to perform, and one output video $O$.\par\smallskip
    The model animates the person in $I$ so that they perform the motion of $R$ in the scene and from the viewpoint of $I$, changed only as the text $T$ asks.\par\smallskip
    \textbf{Edit (Y/N).} For most of the clip, does the output make the change requested by $T$, including any direction of travel it specifies?\par
    \textbf{Motion (Y/N).} Does it preserve the steps, path, timing and style that $T$ leaves unchanged?\par
    Reply with JSON only.\par\smallskip
    \hrule height 0.35pt\smallskip
    \textbf{User message}\par\smallskip
    Input image $I$ and instruction $T$. Reference $R$ and output $O$, each shown in 24 evenly spaced frames in temporal order.\par\smallskip
    \textbf{Example scores}\par
    {\fontsize{8}{9.5}\selectfont\ttfamily\char123"edit":"Y", "motion":"N"\char125}
  \end{minipage}}
  \endgroup
  \caption{\textbf{VLM judge prompt for a single output.}}
  \label{fig:supp_judge_prompt}
\end{figure}

\suppsection{Evaluation protocol and baselines}
\label{sec:supp:eval}

\paragraph{Judging an edit.}
A dancer can make the requested change and still lose the steps of the reference. We therefore score two properties separately. \emph{Edit} asks whether the video makes the requested change, and \emph{Motion} asks whether it preserves the remaining reference motion. \emph{Both} requires a Y on each.
The judge (\texttt{gpt-6-astra}, medium reasoning effort) sees $I$, $T$ and one output alongside the reference (\cref{fig:supp_judge_prompt}). When $T$ specifies a walking direction, \emph{Edit} requires the person to move in that direction relative to their own facing. When $T$ asks for the reference motion unchanged, we score only Motion. \Cref{sec:supp:userstudy} relates these judgments to human~\mbox{preferences}.\looseness=-1

\begin{figure*}[!t]
  \centering
  \includegraphics[width=\textwidth]{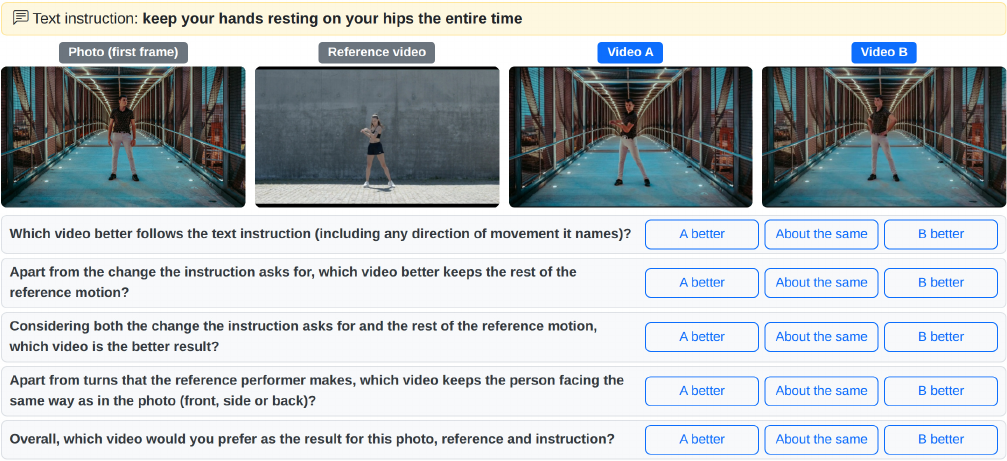}
  \caption{\textbf{User study interface.} On each of five questions, raters could choose \emph{A better}, \emph{About the same} or \emph{B better}.}
  \label{fig:supp_study_interface}
\end{figure*}

\paragraph{Video quality.}

We evaluate video quality with VBench-I2V, the image-to-video benchmark in VBench++~\cite{huangVBenchComprehensiveVersatile2024} (\cref{tab:supp_vq,tab:supp_xdance}). Its I2V score averages subject and background consistency with $I$. The quality score also accounts for motion smoothness, dynamic degree, aesthetic quality and imaging quality. Total is the mean of I2V and quality. We omit camera motion, which no instruction specifies.

\supptocsubsection{Baseline settings}
\label{sec:supp:baselines}

\Cref{tab:supp_runtime} lists the resolution and frame count each method generates natively. We crop videos to landscape and resize them to $832\times480$. If a baseline supports fewer frames than $R$, we sample $R$ with stride 2 or 3 so that one pass covers the motion, and compute errors at those frame times.\looseness=-1

\paragraph{Commercial systems.}
We query Kling~4.0~\cite{web-kling40}, Gemini Omni Flash~1.2~\cite{web-gemini-omni} and Runway Aleph~2~\cite{web-runway-aleph2} through their APIs on the real-world split. Each receives $T$ and a fixed sentence assigning $I$ and $R$ their roles. We use Kling's omni-reference video-to-video mode and trim each system's output to the length of the reference.
Kling~4.0 and Gemini Omni Flash~1.2 take $I$ and $R$ as a reference image and a reference video, whereas the video editor Runway Aleph~2 edits $R$ toward the person and scene of $I$.

On the real-world split, the three commercial systems make the requested edit while preserving the remaining reference motion on 37--61\% of edit items, compared with 76\% for \methodname (\cref{tab:real}).\looseness=-1

\suppsection{Human preferences and VLM judgments}
\label{sec:supp:userstudy}

\supptocsubsection{Agreement with human raters}
\label{sec:supp:agreement}
One hundred Prolific raters made 1{,}000 pairwise comparisons across 70 test cases, 500 against MiniMax H3 and 500 against SCAIL-2. Of the 659 comparisons on edit items, 332 were against MiniMax H3 and 327 against SCAIL-2.
Raters compared videos A and B for the same $I$, $R$ and $T$ (\cref{fig:supp_study_interface}). Trial order was randomized. Each rater saw \methodname on the left half the time. Edit trials covered Edit, Motion, Both, Orientation and overall preference. Copy trials covered Motion (for all of $R$), Orientation and overall preference. \Cref{fig:userstudy} gives the vote shares.

\paragraph{Matching the votes.}

Human raters compare two videos, whereas the VLM scores each video on its own. To compare their judgments, we use the two VLM scores to assign a preference on the same pair for each criterion (Edit, Motion and Both). If only one video receives Y, the judge prefers that video. Two Ys or two Ns give a tie. Over all paired votes, we count a match when both choose the same video or both call a tie (\cref{tab:supp_human_agreement}). Following MT-Bench (Table~5, setting~S2)~\cite{zheng2023judging}, we also report agreement on the subset where both choose a winner.

\begin{table}[!htb]
  \centering
  \footnotesize
  \caption{\textbf{Agreement between human raters and the VLM judge.} The counts are individual rater votes. The full set includes ties. In the right-hand columns, both the rater and the judge chose a winner.}
  \label{tab:supp_human_agreement}
  \begin{tabular*}{\linewidth}{@{\extracolsep{\fill}}lrrrr@{}}
    \toprule
      & \multicolumn{2}{c}{All paired votes} & \multicolumn{2}{c}{Both choose a winner} \\
    \cmidrule(lr){2-3}\cmidrule(l){4-5}
    Criterion & Agreement & Votes & Agreement & Votes \\
    \midrule
    Edit   & 61\% & 659     & 96\% & 318 \\
    Motion & 45\% & 1{,}000 & 80\% & 287 \\
    Both   & 49\% & 659     & 88\% & 301 \\
    \bottomrule
  \end{tabular*}
\end{table}

When both choose a winner, raters and the judge select the same video on 80--96\% of votes across the three questions. The aggregate comparisons also agree on Edit and Both. Raters prefer \methodname over each baseline on these two questions (\cref{fig:userstudy}), and the judge gives it higher success rates on both criteria (\cref{tab:real}).
For Motion, human raters chose a winner on 763 of the 1{,}000 votes. The VLM chose a winner on 287 of those votes and called a tie on the other 476. Two videos can both preserve enough of the reference motion to receive Y even if a viewer prefers the timing of one. These one-sided ties help explain the gap between 45\% agreement on all votes and 80\% when both choose a winner. VideoReward~\cite{NEURIPS2025_76227feb} likewise finds that raters distinguish videos with equal pointwise scores. FlowPortrait~\cite{tan2026flowportraitreinforcementlearningaudiodriven} reports both the coverage and accuracy of its non-tied predictions.

\supptocsubsection{Comparison with Qwen3-VL}
\label{sec:supp:qwen}
To test whether the ranking depends on the choice of judge, we evaluate \methodname and the two user-study baselines with the open-weight Qwen3-VL~\cite{bai2025qwen3vl} on the same 435 real-world edit items as \texttt{gpt-6-astra} (\cref{tab:supp_judges}). Qwen3-VL accepts more outputs from every method on each criterion. Despite these higher pass rates, the two judges give the same order on Edit, Motion and Both, with \methodname first, MiniMax H3 second and SCAIL-2 third.

\begin{table}[!htb]
  \centering
  \footnotesize
  \setlength{\tabcolsep}{2pt}
  \caption{\textbf{Video success rates under two VLM judges.} Each entry is the percentage of a method's outputs that pass the indicated criterion on the same 435 real-world edit items. The \texttt{gpt-6-astra} rates also appear in \cref{tab:real}. Best in bold, second best underlined.}
  \label{tab:supp_judges}
  \begin{tabular*}{\linewidth}{@{\extracolsep{\fill}}l ccc ccc@{}}
    \toprule
     & \multicolumn{3}{c}{\texttt{gpt-6-astra}} & \multicolumn{3}{c}{Qwen3-VL} \\
    \cmidrule(lr){2-4}\cmidrule(l){5-7}
    Method & Edit & Motion & Both & Edit & Motion & Both \\
    \midrule
    SCAIL-2 & 11 & 72 & 9 & 13 & 79 & 10 \\
    MiniMax H3 & \underline{71} & \underline{80} & \underline{61} & \underline{79} & \underline{83} & \underline{69} \\
    \midrule
    \methodname & \textbf{87} & \textbf{84} & \textbf{76} & \textbf{94} & \textbf{89} & \textbf{85} \\
    \bottomrule
  \end{tabular*}
\end{table}

\clearpage

\suppsection{Animation quality and motion transfer}
\label{sec:supp:results}

Can \methodname still copy a reference motion faithfully after training for editing? We fine-tune on full-body renders and test motion copying on TikTok~\cite{jafarian2021tiktok} and X-Dance~\cite{zhangSteadyDancerHarmonizedCoherent2026}. The TikTok clips frame performers from the waist or thighs up. On X-Dance, the motion drives a different character, sometimes shown only from the waist up.
Under the copy instruction, \methodname outperforms its base model, \mbox{Wan-Animate-2}, on all five TikTok and all six \mbox{X-Dance} metrics (\cref{tab:supp_tiktok,tab:supp_xdance}). 

\supptocsubsection{Self-driven animation on TikTok}
\label{sec:supp:tiktok}
On TikTok, the driving video $R$ is also the target and $I$ is its first frame. Comparing directly with the recording measures how well the output reconstructs the performer, scene and motion.
\methodname, Wan-Animate-2, MiniMax H3 and end-to-end SCAIL-2 take the RGB video as input. Pose-driven SCAIL-2, VACE and UniAnimate-DiT take a pose rendering of $R$. Following MagicAnimate~\cite{xuMagicAnimateTemporallyConsistent2023}, we report frame-level PSNR, SSIM, LPIPS and FID~\cite{heusel2017fid}, and video-level FVD (\cref{tab:supp_tiktok}).
End-to-end SCAIL-2 leads on all five metrics, with a PSNR of 24.84\,dB. \methodname ranks second on all five and improves on its base model on every measure. Its PSNR reaches 21.89\,dB, compared with 19.21\,dB for pose-driven \mbox{SCAIL-2}.

\begin{table}[H]
  \centering
  \footnotesize
  \setlength{\tabcolsep}{3pt}
  \caption{\textbf{Self-driven TikTok animation}~\cite{jafarian2021tiktok}. $I$ is the first frame of $R$. Models receive the target RGB video $R$ or its rendered poses. Best in bold, second best underlined.}
  \label{tab:supp_tiktok}
  \resizebox{\columnwidth}{!}{%
  \begin{tabular}{@{}l ccccc@{}}
    \toprule
    Method & PSNR$\uparrow$ & SSIM$\uparrow$ & LPIPS$\downarrow$ & FVD$\downarrow$ & FID$\downarrow$ \\
    \midrule
    Wan-Animate-2 & 17.37 & 0.640 & 0.199 & 306.5 & 51.2 \\
    SCAIL-2, end-to-end & \textbf{24.84} & \textbf{0.865} & \textbf{0.064} & \textbf{101.5} & \textbf{23.6} \\
    SCAIL-2, driven by pose & 19.21 & 0.690 & 0.162 & 164.2 & 37.6 \\
    MiniMax H3 & 17.62 & 0.600 & 0.161 & 153.4 & 31.2 \\
    VACE & 12.41 & 0.415 & 0.439 & 531.2 & 130.8 \\
    UniAnimate-DiT & 20.76 & 0.763 & 0.138 & 159.4 & 39.1 \\
    \midrule
    Ours & \underline{21.89} & \underline{0.764} & \underline{0.131} & \underline{141.6} & \underline{29.5} \\
    \bottomrule
  \end{tabular}}
\end{table}

\supptocsubsection{Cross-subject animation on X-Dance}
\label{sec:supp:xdance}
X-Dance asks the character in $I$ to perform the motion of a different person. We evaluate whether the character remains recognizable and moves coherently from frame to frame.
Across 35 X-Dance image--video pairs, \methodname ranks second on VBench-I2V total (86.4 versus 87.9 for MiniMax H3). Its mean temporal consistency is the highest in \cref{tab:supp_xdance}.

\begin{table}[t]
  \centering
  \footnotesize
  \setlength{\tabcolsep}{3pt}
  \caption{\textbf{Cross-subject animation on X-Dance}~\cite{zhangSteadyDancerHarmonizedCoherent2026}. Video-Bench~\cite{han2025videobench} rates imaging quality (IQ), temporal consistency (TC) and appearance consistency (AC) from 1 to 5. Best in bold, second best underlined. 
  }
  \label{tab:supp_xdance}
  \begin{tabular*}{\columnwidth}{@{\extracolsep{\fill}}l ccc ccc@{}}
    \toprule
     & \multicolumn{3}{c}{VBench-I2V$\uparrow$} & \multicolumn{3}{c}{Video-Bench$\uparrow$} \\
    \cmidrule(lr){2-4}\cmidrule(l){5-7}
    Method & Total & I2V & Quality & IQ & TC & AC \\
    \midrule
    Wan-Animate-2 & 79.5 & 81.2 & 77.8 & 3.09 & 2.47 & 3.83 \\
    SCAIL-2 & 84.9 & 89.1 & 80.7 & 3.74 & 2.32 & 4.29 \\
    UniAnimate-DiT & 83.6 & 87.7 & 79.6 & 3.61 & 2.48 & 3.81 \\
    DisMo & 86.0 & \textbf{93.9} & 78.2 & 2.79 & \underline{2.69} & 3.00 \\
    Video-As-Prompt & 81.9 & 89.4 & 74.3 & 3.31 & 2.37 & 3.28 \\
    VACE & 76.0 & 71.2 & \underline{80.9} & 3.36 & 2.00 & 2.00 \\
    MiniMax H3 & \textbf{87.9} & \textbf{93.9} & \textbf{82.0} & \textbf{4.78} & 2.43 & \textbf{4.94} \\
    \midrule
    Ours & \underline{86.4} & \underline{92.4} & 80.4 & \underline{4.03} & \textbf{3.12} & \underline{4.32} \\
    \bottomrule
  \end{tabular*}
\end{table}

\paragraph{Video quality on the real-world split.}
On real-world edit and copy outputs, \methodname leads on Total (88.5) and I2V (96.1). Its Quality score of 80.9 ranks second to \mbox{SCAIL-2} (81.7) in \cref{tab:supp_vq}.

\begin{table}[!htb]
  \centering
  \footnotesize
  \setlength{\tabcolsep}{4pt}
  \caption{\textbf{Video quality on the real-world split} (\cref{tab:real}). VBench-I2V~\cite{huangVBenchComprehensiveVersatile2024} reports input-image consistency (I2V) and video quality (Quality). Total is their mean. Best in bold, second best underlined.}
  \label{tab:supp_vq}
  \resizebox{\ifdim\width>\linewidth\linewidth\else\width\fi}{!}{%
  \begin{tabular}{@{}l ccc@{}}
    \toprule
     & \multicolumn{3}{c}{VBench-I2V$\uparrow$} \\
    \cmidrule(l){2-4}
    Method & Total & I2V & Quality \\
\midrule
    \multicolumn{4}{@{}l}{\emph{Open models}} \\
    Wan-Animate-2~\cite{wangWanAnimate2PushingApplication2026} & 82.4 & 87.2 & 77.6 \\
    SCAIL-2~\cite{yanSCAIL2UnifyingControlled2026} & 86.4 & 91.0 & \textbf{81.7} \\
    UniAnimate-DiT~\cite{wangUniAnimateDiTHumanImage2025} & 85.7 & 91.2 & 80.3 \\
    DisMo~\cite{ressler-antalDisMoDisentangledMotion2025} & 85.3 & 95.8 & 74.9 \\
    Video-As-Prompt~\cite{bianVideoAsPromptUnifiedSemantic2025} & 82.0 & 90.0 & 74.0 \\
    VACE~\cite{jiangVACEAllinOneVideo2025} & 74.7 & 70.6 & 78.8 \\
    MiniMax H3~\cite{web-minimax-h3} & \underline{87.9} & 95.3 & 80.4 \\
    \midrule
    \multicolumn{4}{@{}l}{\emph{Pipelines built for this task}} \\
    Caption relay & 86.5 & \underline{96.0} & 77.0 \\
    3D cascade, TMED~\cite{athanasiouMotionFixTextDriven3D2024} & 81.7 & 85.9 & 77.5 \\
    \midrule
    Ours & \textbf{88.5} & \textbf{96.1} & \underline{80.9} \\
    \bottomrule
  
  \end{tabular}}
\end{table}

\suppsection{Qualitative comparison and results}
\label{sec:supp:qualitative}
In the loft (\cref{fig:supp_qual}), \methodname keeps the dance steps while lowering or extending the arms as instructed. SCAIL-2 turns the dancer toward the reference camera and shifts their position in the room. MiniMax H3 drops the extended-arm pose. The caption relay extends the arms but changes~the~footwork.

The martial artist performs the same knee lift, wide step and crouch with hands at the chin or on the hips. SCAIL-2 repeats nearly the same arm movements in both sequences.

The galleries extend these examples to gait and posture (\cref{fig:supp_gallery}) and to stylized characters following human and animal motion (\cref{fig:supp_animals,fig:supp_animalstyle}). 

\onecolumn
\raggedbottom

\newcommand{\suppplate}[5][figs/fig_supp_visual_examples.pdf]{%
  \par\noindent\begin{minipage}{\textwidth}
  \centering
  \captionsetup{type=figure}
  \includegraphics[page=#2,width=#3\textwidth]{#1}\par
  \caption{#4}#5
  \end{minipage}\par}

\begingroup
\captionsetup[figure]{skip=10pt}
\suppplate[figs/fig_supp_qualitative_comparisons.pdf]{2}{1.0}{\textbf{Arm and hand edits on two dance references.}
Each block shows the input image $I$ and reference frames $R$ in temporal order. Each row shows one method under the two instructions. Corresponding columns show the same instant.}
{\label{fig:supp_qual}}

\newpage
\suppplate[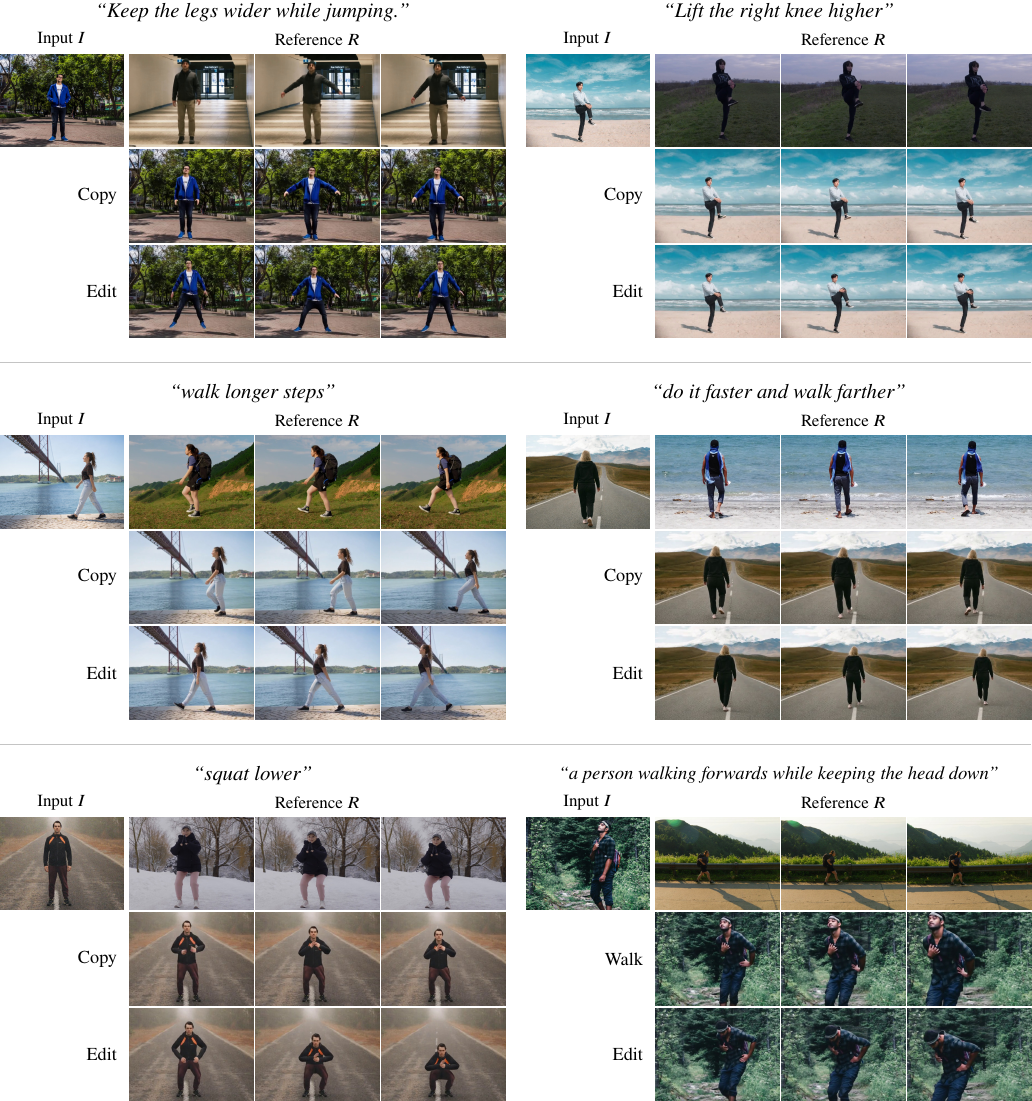]{1}{0.995}{\textbf{Edits to gait, posture and head position.}
Each panel shows the input image $I$ and three frames of the reference $R$, with outputs at the same times below. In the speed edit, the walker covers more ground in the same time. In the head edit, the walker looks down while continuing forward. 
}
{\label{fig:supp_gallery}}

\newpage
\suppplate[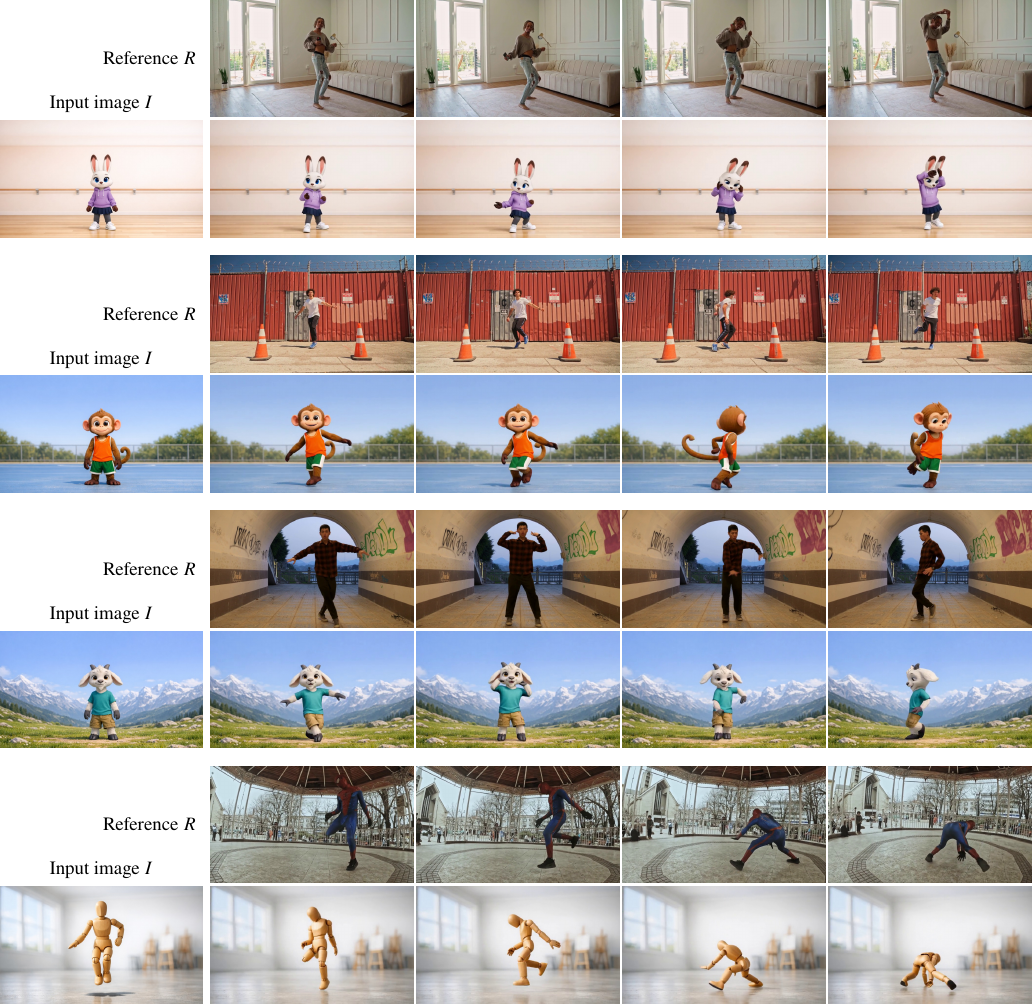]{1}{0.99}{\textbf{Filmed human motion drives stylized characters.}
Each example pairs one input image $I$ (left) with one filmed reference $R$ (top row). The four output frames below show the same instants. The rabbit raises its arms with the dancer, the monkey shuffles, the goat performs a hip-hop sequence, and the wooden mannequin hops before dropping to the floor.}
{\label{fig:supp_animals}}
\endgroup
\phantomsection\label{sec:supp:generalization}

\newpage
\suppplate[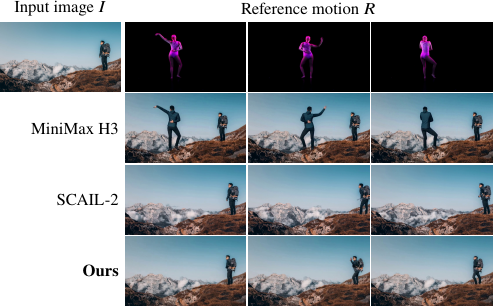]{4}{0.95}{\textbf{Copying animal motion.}
The input image is on the left of each output row, with the reference directly above. The origami goat starts from a restyled reference frame and leaps across the rocks. The brass horse trots. The toy dragon starts in a different pose and is seen from a different angle, yet its legs follow the rhythm of the retriever's gallop.}
{\label{fig:supp_animalstyle}}

\suppsection{Limitations and failure cases}
\label{sec:supp:limitations}
Keeping the hands at the chin removes the support a dancer needs for floor work. The same conflict arises in a handstand (\cref{fig:supp_failure}). In both edits, \methodname moves the hands while the rest of the body continues as if they still bore weight.

\medskip
\suppplate[figs/fig_supp_gait_and_floorwork.pdf]{2}{0.99}{\textbf{Conflict between instruction and reference motion.}
Both panels compare the copy instruction with the request to keep the hands at the chin. In the copies, the hands support the dancer during the floor moves and the handstand. In the edits, the hands move to the chin and the body floats above the floor.}
{\label{fig:supp_failure}\label{fig:supp_failure_float}}

\twocolumn
\raggedbottom

{
    \small
    \bibliographystyle{ieeenat_fullname}
    \bibliography{main, references_luchao}
}

\end{document}